\documentclass[11pt]{article}

\usepackage[final]{acl}

\usepackage{times}
\usepackage{latexsym}

\usepackage{latexsym}
\usepackage{amsmath,amssymb}
\usepackage{booktabs}
\usepackage{graphicx}
\usepackage{hyperref}
\usepackage{enumitem}
\usepackage{titlesec}
\usepackage{authblk}
\usepackage{natbib}
\usepackage{fvextra}
\usepackage{tikz}
\usetikzlibrary{arrows.meta, positioning}

\titlespacing*{\section}{0pt}{1.4ex plus 1ex minus .2ex}{0.8ex plus .2ex}
\titlespacing*{\subsection}{0pt}{1.1ex plus 1ex minus .2ex}{0.6ex plus .2ex}

\hypersetup{colorlinks=true, linkcolor=blue, citecolor=blue, urlcolor=blue}

\title{\vspace{-1em}A Multimodal LLM-as-Judge System with Calibrated Ensembling\\ for the Analogy Evaluation Challenge\vspace{-0.5em}}

\author{Ken Yano}
\affil{Artificial Intelligence Research Center (AIRC)\\
National Institute of Advanced Industrial Science and Technology (AIST) \\
\texttt{yano.ken@aist.go.jp}}
\date{}

\begin{document}
\maketitle
\vspace{-2em}

\begin{abstract}
This paper describes our submission to the Analogy Evaluation Challenge, a shared task extending the Long-Form Analogy Evaluation Challenge \citep[GenChal at INLG;][]{bhavya2024long} to multimodal analogies that pair explanatory text with a short animation. Our system scores each analogy--animation pair on six ordinal criteria -- three text criteria (Target Concept Coverage, Mapping Strength, Metaphoricity) and three video criteria (Visual Clarity, Visual Alignment, Visual Engagement) -- using a rubric-conditioned, multimodal LLM-as-judge that consumes the analogy text together with evenly sampled video frames in a single call. We further explore two lightweight, gradient-free ways of adapting the judge to the small (12-example) labeled validation set: text-only few-shot exemplars and post-hoc per-criterion linear score calibration, together with plurality-vote ensembling across repeated judge calls and a cheap non-LLM feature-based baseline for comparison. We report the evaluation protocol used for scoring and outline concrete directions for improving agreement with human ratings under the task's very low-resource labeled-data regime.
\end{abstract}

\section{Task Description}
\label{sec:task}

The Analogy Evaluation Challenge\footnote{\url{https://huggingface.co/spaces/analogy-evaluation/Analogy-Evaluation-Challenge}} is a shared task organized as a Generation Challenges (GenChal) track of INLG 2026. It extends the original \emph{Long-Form Analogy Evaluation Challenge} \citep{bhavya2024long}, which asked participants to automatically score \emph{text-only} generated analogies explaining a target concept, to a \textbf{multimodal} setting in which each analogy is additionally illustrated by a short explanatory animation.

\paragraph{Data.} Each instance in the released dataset\footnote{\url{https://huggingface.co/datasets/analogy-evaluation/challenge-dataset}} consists of a \texttt{target} concept, a short \texttt{description} of that concept, a natural-language \texttt{analogy} that explains the concept via a source domain, and a \texttt{video} field giving the repo-relative path to the corresponding animation. The dataset provides a \texttt{validation} split of 12 examples and a \texttt{test} split of 62 examples; there is no \texttt{train} split, so any adaptation to the task must work in an extremely low-resource, few-shot regime.

\paragraph{Evaluation criteria.} Every instance is rated on six ordinal criteria, summarized in Table~\ref{tab:criteria}. The three text criteria (\textbf{TCC}, \textbf{MS}, \textbf{M}) are scored on a 3-point (0--2) scale, and the three video criteria (\textbf{VC}, \textbf{VA}, \textbf{VE}) on a 4-point (0--3) scale; higher is better on every criterion. The task requires a system that automatically predicts these six scores, which we compare against gold human ratings using rank-correlation- and agreement-based metrics (Section~\ref{sec:metrics}).

\begin{table}[t]
\centering
\small
\begin{tabular}{@{}lll@{}}
\toprule
\textbf{Code} & \textbf{Criterion} & \textbf{Scale} \\
\midrule
TCC & Target Concept Coverage & 0--2 \\
MS  & Mapping Strength        & 0--2 \\
M   & Metaphoricity           & 0--2 \\
VC  & Visual Clarity / Design & 0--3 \\
VA  & Visual Alignment        & 0--3 \\
VE  & Visual Engagement       & 0--3 \\
\bottomrule
\end{tabular}
\caption{The six evaluation criteria. TCC/MS/M apply to the analogy text; VC/VA/VE apply to the accompanying animation.}
\label{tab:criteria}
\end{table}

\section{Related Work}
\label{sec:related}

\paragraph{Analogy generation and evaluation.} The GenChal task we build on \citep{bhavya2024long} extends a line of work on LLM-based analogy production: \citet{bhavya-etal-2022-analogy} first showed that prompting InstructGPT can generate concept-explaining analogies of reasonable quality, motivating the need for a scalable, automatic way to \emph{evaluate} such analogies as generation systems improve and human rating stops scaling.

\paragraph{LLM-as-a-judge.} Using an LLM to score another system's output is now a standard alternative to reference-based metrics for open-ended generation. \citet{liu-etal-2023-geval} propose G-Eval, pairing GPT-4 with a chain-of-thought-derived evaluation form for large gains in human correlation on summarization and dialogue; \citet{zheng2023judging} validate LLM judges against human preference at scale (MT-Bench, Chatbot Arena) while cataloging systematic judge biases -- position, verbosity, self-preference. Our rubric-conditioned prompt is a domain-specific instance of this form-filling paradigm, fixed to a closed six-field ordinal schema rather than an open-ended preference.

\paragraph{Multimodal judges for video.} Extending an LLM judge to video requires a backbone that can ground text in visual/temporal content; \citet{maaz-etal-2024-video} show a video-adapted visual encoder connected to an LLM supports detailed, instruction-following video dialogue -- the same general coupling our judge relies on, though we sample discrete frames into a single chat call rather than training a dedicated video encoder, since we have no data to train one on.

\paragraph{Self-consistency and calibration.} Our plurality-vote ensembling is a rubric-scoring analogue of self-consistency decoding, where aggregating multiple sampled reasoning paths improves reliability over one greedy run \citep{wang2023selfconsistency}. Our post-hoc linear calibration is similarly in the spirit of calibrating learned scorers with a simple held-out correction \citep{guo2017calibration}, applied here to discrete ordinal outputs rather than a softmax confidence.

\section{System Description}
\label{sec:system}

\begin{figure*}[t]
\centering
\begin{tikzpicture}[
  node distance=5mm and 5mm,
  box/.style={draw, rounded corners, align=center, minimum height=0.95cm, minimum width=2.2cm, font=\scriptsize, fill=blue!5, inner sep=1pt},
  arr/.style={-{Latex[length=2mm, width=1.6mm]}, thick}
]
\node[box] (data) {Video + text input\\(frames, target,\\description, analogy)};
\node[box, right=of data] (prompt) {Rubric-conditioned\\prompt\\(+ few-shot exemplars)};
\node[box, right=of prompt] (judge) {Multimodal LLM\\judge\\(combined / per-criterion)};
\node[box, right=of judge] (calib) {Post-hoc\\per-criterion\\linear calibration};
\node[box, right=of calib] (ens) {Plurality-vote\\ensembling\\(repeated judge calls)};
\node[box, right=of ens] (out) {Six criterion\\scores\\(TCC/MS/M/VC/VA/VE)};

\draw[arr] (data) -- (prompt);
\draw[arr] (prompt) -- (judge);
\draw[arr] (judge) -- (calib);
\draw[arr] (calib) -- (ens);
\draw[arr] (ens) -- (out);
\end{tikzpicture}
\caption{System pipeline. Video and text are rendered into a rubric-conditioned, optionally few-shot prompt, scored by the multimodal LLM judge, corrected by post-hoc calibration, and combined via plurality-vote ensembling across repeated judge calls.}
\label{fig:pipeline}
\end{figure*}
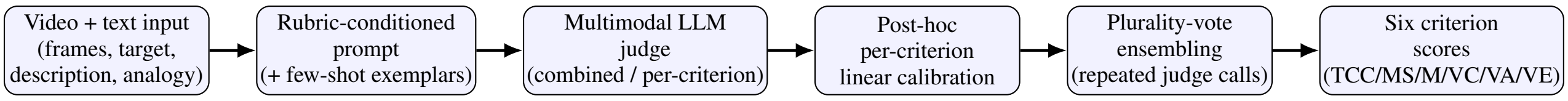

Our submission is a rubric-conditioned, \textbf{multimodal LLM-as-judge} pipeline with two gradient-free adaptation mechanisms, an ensembling stage layered on top, and a lightweight non-LLM baseline for sanity-checking and as a potential ensemble component. The pipeline comprises six modules, summarized below and illustrated in Figure~\ref{fig:pipeline}.

\subsection{Data loading and video preprocessing}
The dataset is downloaded following the procedure documented on its dataset card (a full repository snapshot rather than a plain streaming load), since the \texttt{video} column stores repo-relative path strings rather than an embedded HF video feature. For each instance with an available animation, we extract $n=8$ evenly spaced frames with OpenCV and re-encode them as base64 JPEG images, which is the practical way to expose short animation content to a chat-completion-style multimodal API that accepts image inputs but not raw video.

\subsection{Rubric-conditioned prompt construction}
For each of the six criteria, we maintain an explicit rubric: a one-line question plus a full per-level description of what a 0, 1, 2 (and, for video criteria, 3) score means. At inference time, the rubric for the applicable criteria (text-only, or text+video when a video is present) is rendered into the judge prompt together with the target concept, its description, and the analogy text, and the judge is instructed to follow the rubric's scale definitions rather than its own intuition and to return \emph{only} a flat JSON object with one field per criterion.

\subsection{Multimodal LLM judge}
By default, all applicable criteria are scored in a \emph{single} multimodal API call: the prompt text and the base64-encoded video frames are packed into one multimodal message and sent to a vision-capable chat-completion model (the OpenAI-compatible \texttt{chat.completions} endpoint is used, and the target model is a configurable constant so it can be swapped for another vision-capable model).
We request JSON-object-constrained decoding where supported and fall back to unconstrained decoding with regex-based JSON extraction and up to three retries otherwise. A second, more expensive mode scores each criterion with its own dedicated call -- closer to the per-criterion protocol used by the ancestor task's own GPT-4 baseline -- and is offered as a fallback if combined scoring is found to underperform on the validation split. This form-filling style of prompting follows the same general recipe as G-Eval \citep{liu-etal-2023-geval} and the broader LLM-as-a-judge paradigm \citep{zheng2023judging}, adapted to a closed six-field ordinal schema fixed in advance rather than a judge-derived evaluation plan.

\subsection{Gradient-free adaptation to the labeled validation set}
Given only 12 labeled examples and no training split, we deliberately avoid full fine-tuning and instead use two composable, gradient-free adaptation mechanisms:
\begin{itemize}[nosep,leftmargin=1.2em]
    \item \textbf{Few-shot exemplars.} A configurable number of labeled validation exemplars (concept, description, analogy text, and gold scores -- \emph{text only}, deliberately excluding their video frames to avoid bloating the request and to avoid the judge confusing which frames belong to which example) are prepended to the judge prompt as calibration context, with automatic exclusion of an exemplar from its own scoring call to prevent leakage when self-evaluating the validation split.
    \item \textbf{Post-hoc linear calibration.} A degree-1 least-squares fit (predicted $\rightarrow$ gold) is learned independently per criterion from the validation predictions and applied to unlabeled predictions before submission, with the corrected score clipped to that criterion's own valid range (0--2 for text, 0--3 for video). Given $n=12$, this is close to the practical ceiling of what the data can support (2 free parameters per criterion), so criteria with too few valid paired points fall back to an identity (no-op) calibrator rather than fitting noise, in the same spirit as post-hoc confidence calibration for learned scorers \citep{guo2017calibration} but applied to discrete ordinal scores rather than a continuous softmax confidence.
\end{itemize}

\subsection{Ensembling}
Because LLM judgments are stochastic, we run the judge multiple times (e.g.\ across seeds, temperatures, or prompt variants) and aggregate the resulting per-example, per-criterion predictions by plurality voting. Since the ratings are ordinal rather than unordered categories, ties in vote count are broken by the value closest to the cell's median vote rather than an arbitrary first/lowest choice, avoiding a directional bias that a naive tie-break would introduce. This is a rubric-scoring analog of self-consistency decoding \citep{wang2023selfconsistency}, aggregating independent judge calls rather than independent reasoning chains.

\subsection{Non-LLM baseline}
As a fast, cheap point of comparison, and a candidate ensemble component, we also implement a feature-based baseline that trains a small per-criterion regressor on hand-crafted features: for text, analogy length, an approximate sub-analogy count, a self-repetition score, sentence-embedding cosine similarity between the analogy and the concept description, and Flesch reading ease; for video, clip duration, a scene-change count, and mean frame-to-frame visual variance. With only 12 labeled points to fit on, this baseline is treated as a directional sanity check on the LLM judge rather than a competitive standalone system.

\section{Experimental Setup}
\label{sec:metrics}

We evaluate predictions on the validation split against gold human ratings using the metric suite from the ancestor task's official protocol \citep{bhavya2024long}: Kendall's $\tau_b$; $\tau_b$ after outlier removal (points whose prediction is an outlier under the standard $1.5\times$IQR rule are dropped before recomputing $\tau_b$); pairwise accuracy with tie calibration (predicted scores within a fixed $\varepsilon$ of each other are treated as a predicted tie, and accuracy credits both correctly ordered pairs and correctly predicted ties); Krippendorff's $\alpha$, a chance-corrected agreement coefficient suited to ordinal, incomplete-coverage annotations \citep{artstein-poesio-2008-survey}; and mean squared error. We also report Spearman's $\rho$ as a standard rank-correlation measure, since the task evaluates rank correlation. All metrics are computed per criterion and are undefined/skipped for a given pair when either the gold or predicted value is missing (e.g.\ text-only instances for the video criteria).

Our primary configuration is the combined single-call multimodal (OpenAI gpt-5.6) judge with $n=8$ sampled frames, four few-shot exemplars, and identity calibration (i.e.\ raw judge output) as the conservative default. The sample few-shot prompt is shown in Appendix \ref{app:prompt}.
We evaluate the calibrated, per-criterion, and majority-vote ensemble variants described in Section~\ref{sec:system} as ablations on the validation split before applying them to the test split.

\section{Future Directions}
\label{sec:future}

Several directions could plausibly improve agreement with human ratings, in roughly increasing order of implementation effort:

\begin{itemize}[nosep,leftmargin=1.2em]
    \item \textbf{Ablate combined vs.\ per-criterion judging} on the validation split rather than defaulting to the cheaper combined-call mode, since the ancestor task's own GPT-4 baseline judges each criterion separately and may better isolate criteria that the model tends to conflate (e.g.\ Mapping Strength vs.\ Metaphoricity) when scored jointly.
    \item \textbf{More robust use of the 12-point validation set}, e.g.\ leave-one-out or bootstrap resampling when fitting the per-criterion calibrators, to estimate uncertainty in the fitted slope/intercept rather than relying on a single point estimate from an already very small sample.
    \item \textbf{Ensembling the LLM judge with the feature-based baseline} (e.g.\ a small stacked or weighted combination) rather than treating the baseline purely as a sanity check, since the two error profiles (LLM misjudgment vs.\ shallow lexical/visual heuristics) are likely to be at least partially uncorrelated.
    \item \textbf{Multi-model / multi-prompt self-consistency}, extending the current majority-vote ensembler to aggregate across different judge backbones (e.g.\ an OpenAI model and a Claude-family model, given the judge call is already provider-agnostic in its interface) in addition to repeated calls to the same model, which may reduce systematic single-model biases more than repeated sampling alone.
    \item \textbf{Adaptive frame sampling} for the video criteria -- replacing uniform 8-frame sampling with scene-change-aware sampling (reusing the scene-change detector already implemented for the feature baseline) so that frames are concentrated where the animation content actually changes, which should particularly help Visual Alignment and Visual Engagement.
    \item \textbf{Empirical tuning of the tie-calibration epsilon} used for pairwise accuracy, rather than a fixed hyperparameter, following the calibrated-threshold idea in the tie-matters literature the ancestor task's protocol is based on.
    \item \textbf{True gradient-based fine-tuning} of a smaller open vision-language model, if and when more labeled data becomes available (e.g.\ from a future release of test-split gold ratings), since 12 examples is far below any reasonable minimum for fine-tuning today.
    \item \textbf{Refine rubric wording} for each score level using the official rubric text, if released by the organizers, since our current per-level descriptions reflect our operationalization of the challenge's one-line criterion definitions rather than the organizers' original rubric language.
\end{itemize}

\section{Conclusion}
We presented a multimodal LLM-as-judge system for the Analogy Evaluation Challenge that scores text-and-video analogies against six rubric-defined ordinal criteria in a single multimodal call, and that adapts to the task's very small labeled validation set through few-shot exemplars and post-hoc linear calibration rather than fine-tuning, with plurality-vote ensembling across repeated judge calls and a lightweight feature-based baseline for comparison. We outline the evaluation protocol used to score the system before submission and provide concrete, low-resource-appropriate directions for future improvement.

\section*{Acknowledgments}
This paper is based on results obtained from a project, JPNP26013, commissioned by the New Energy and Industrial Technology Development Organization (NEDO).

\bibliography{custom}

\onecolumn

\appendix
\section{Four-shot prompt}
\label{app:prompt}
The following is a four-shot prompt sample we used for this task. The four-shot samples are randomly selected from the dev dataset. A single prompt evaluates all six criteria.

\begin{Verbatim}[breaklines=true, fontsize=\small]
Here are some already-scored examples to calibrate your judgments against:

--- Example 1 ---
CONCEPT: Token (in AI/LLMs)
CONCEPT DESCRIPTION: A tokenizer receives raw text. Based on a fixed vocabulary learned from data, it scans the text and breaks it into a sequence of individual, standardized units (words, subwords, or characters). Each unique unit is then mapped to an integer, creating a numerical sequence that is the only format the model can mathematically process.
ANALOGY TEXT:
Think of how a compiler works. It receives your raw source code. The compiler first understands the program's overall meaning. Based on this understanding, it then scans the text and breaks it into a sequence of individual, standardized units. These units are the only format the rest of the compiler can process.
GOLD SCORES: {"TCC": 2, "MS": 2, "M": 2, "VC": 0, "VA": 1, "VE": 0}

--- Example 2 ---
CONCEPT: Internet Protocol (IP) address
CONCEPT DESCRIPTION: A numeric label (IPv4 or IPv6) used to route packets to and from networked devices.
ANALOGY TEXT:
Think of a CPU needing to access a specific byte of data in RAM. The entire RAM is a vast space, but each byte has a unique, numeric memory address (the IP address). When the CPU wants to read or write data, it doesn't scan all of RAM; it sends a request containing that exact memory address. The memory controller then uses this address to go directly to that single location (the networked device) to fetch or place the data (the packet). Without this unique numeric address, the CPU would have no way to specify which byte it wants to communicate with.
GOLD SCORES: {"TCC": 1, "MS": 2, "M": 1, "VC": 2, "VA": 3, "VE": 2}

--- Example 3 ---
CONCEPT: Transfer learning
CONCEPT DESCRIPTION: A technique where knowledge gained from training on one task or domain is reused to accelerate or improve learning on a different but related task.
ANALOGY TEXT:
Transfer Learning is Piano Practice Progression.:
Imagine you're learning to play the piano. Instead of starting from scratch with a complex classical piece, you first master basic scales and chord progressions.

When you later approach that classical piece, you're not starting from zero - you're transferring your knowledge of notes, finger positioning, and rhythm from your earlier practice. The new piece is different, but your foundational skills make learning it much faster and more effective.

In transfer learning:
- The basic piano skills represent the knowledge gained from the initial training task
- The classical piece represents the new, related task
- Your ability to learn the new piece faster represents the accelerated learning
- The connections you make between familiar patterns and new ones represent how the model adapts pre-learned features
- The fact that both tasks involve piano playing represents how the domains must be related for transfer to work effectively

Just as a pianist doesn't need to relearn how to read music for each new piece, a model using transfer learning doesn't need to relearn basic patterns it has already mastered.
GOLD SCORES: {"TCC": 1, "MS": 2, "M": 1, "VC": 1, "VA": 1, "VE": 2}

--- Example 4 ---
CONCEPT: firewall
CONCEPT DESCRIPTION: A network security system with rules to control incoming and outgoing traffic.
ANALOGY TEXT:
Firewall is a Strict Doorman.:
Imagine you run a fancy restaurant with a strict doorman at the entrance. Anyone wanting to come in or go out must pass through this doorman. He checks a list of rules: who’s on the VIP list, who looks suspicious, and what items are allowed in or out. If someone or something doesn’t fit the rules, the doorman immediately stops them at the door. This way, only approved guests can enter, and only allowed items can leave.
GOLD SCORES: {"TCC": 2, "MS": 2, "M": 2, "VC": 1, "VA": 2, "VE": 2}

--- End of examples ---

Now score this NEW example:

CONCEPT: Overfitting
CONCEPT DESCRIPTION: A situation in which a machine-learning model fits noise or spurious patterns in the training data, performing well on that data but generalizing poorly to new, unseen examples.

ANALOGY TEXT:
Overfitting is Memorizing the Textbook Instead of Understanding the Concepts.:
Imagine a student who memorizes an entire textbook word-for-word before an exam. During the test, they can perfectly answer questions that come directly from the book, reciting exact passages. However, when faced with questions that ask them to apply concepts in new situations or explain ideas in their own words, they struggle completely.

The student (the model) has "memorized" the textbook (training data) so precisely that they've learned not just the important concepts but also irrelevant details like specific wording and examples (the noise). They've focused so much on remembering every detail that they missed the underlying principles.

When test questions match the textbook exactly (like the training data), they excel. But for questions that require understanding and application (like new, unseen examples), they perform poorly because they've memorized rather than understood.

The accompanying animation is provided as a sequence of evenly-sampled frames below.

Rate the analogy (and, if provided, its animation) on EVERY criterion below, strictly following each criterion's scale. Use "N/A" only where the rubric explicitly allows it.

### TCC (Target Concept Coverage) -- scale: 0-2, higher is better
How well does the analogy cover the topics/aspects present in the target concept's definition?
  0 - Covers little to none of the target concept's key aspects.
  1 - Covers some of the target concept's key aspects, with notable gaps.
  2 - Comprehensively covers the target concept's key aspects from the definition.

### MS (Mapping Strength) -- scale: 0-2, higher is better
Logical soundness and consistency of the source-target correspondence -- do the relationships asserted between elements of the source map coherently and consistently onto the corresponding relationships in the target, without contradiction or reaching?
  0 - No coherent mapping; correspondences are illogical, inconsistent, or absent.
  1 - Partial mapping; correspondences are somewhat logical, with notable stretches or inconsistencies.
  2 - Strong mapping; correspondences are logically sound and consistent throughout.

### M (Metaphoricity) -- scale: 0-2, higher is better
Conceptual distance between the source and target concept -- not the source and target being nearly identical (trivial, barely metaphorical), but a source domain that is meaningfully different from the target while still mapping onto it in an illuminating way. Higher is better: a well-chosen, illuminating distance scores higher than a trivial or near-identical comparison.
  0 - Source and target are essentially the same thing/domain; little to no real metaphorical distance.
  1 - Source and target come from moderately different domains, with a reasonably illuminating mapping.
  2 - Source and target come from distinctly different domains, mapped in a rich and illuminating way.

### VC (Visual Clarity / Design) -- scale: 0-3, higher is better
How clearly do visual elements (objects, motion) represent what the text describes?
  0 - Visual elements are unclear or confusing; hard to tell what objects/motion represent.
  1 - Visual elements are somewhat clear, with noticeable confusing or cluttered moments.
  2 - Visual elements are mostly clear, with minor points of confusion.
  3 - Visual elements (objects, motion) clearly and legibly represent the text throughout.

### VA (Visual Alignment) -- scale: 0-3, higher is better
How accurately does the animation cover the textual analogy -- does what's shown on screen correspond to what the text describes at each point, without omitting or misrepresenting parts of the analogy?
  0 - The animation doesn't correspond to the textual analogy's content.
  1 - Weak correspondence; the animation covers only a small part of the textual analogy accurately.
  2 - Mostly accurate correspondence; covers most of the textual analogy, with some gaps or mismatches.
  3 - Accurately covers the textual analogy throughout, closely matching its content.

### VE (Visual Engagement) -- scale: 0-3, higher is better
How effectively does the animation hold the viewer's attention (pacing, visual interest, style)?
  0 - Disengaging; a viewer would likely lose interest quickly.
  1 - Somewhat engaging, with noticeable dull or confusing stretches.
  2 - Mostly engaging, with minor lapses in pacing or visual interest.
  3 - Effectively holds attention throughout; well-paced and visually engaging.

Respond with ONLY this JSON object (no markdown fences, no extra text):
{"TCC": <score or "N/A">, "MS": <score or "N/A">, "M": <score or "N/A">, "VC": <score or "N/A">, "VA": <score or "N/A">, "VE": <score or "N/A">}


\end{Verbatim}

\end{document}